\documentclass{paper}

\usepackage{booktabs}
\usepackage{subcaption}
\usepackage{orcidlink}

\title{The Algonauts Project 2027 Challenge:\\
How the Human Brain Makes Sense of Video Games}
\hypersetup{pdftitle={The Algonauts Project 2027 Challenge: How the Human Brain Makes Sense of Video Games}}

\author{%
  Domenic Bersch\,\orcidlink{0009-0009-6235-7738} \affmark{1} \And
  Alessandro T. Gifford\,\orcidlink{0000-0002-8923-9477} \affmark{2} \And
  Marie St-Laurent\,\orcidlink{0009-0004-6315-9702} \affmark{3} \And
  Yann Harel\,\orcidlink{0000-0002-8970-1983} \affmark{4} \And
  Basile Pinsard\,\orcidlink{0000-0002-4391-3075} \affmark{3} \AND
  Julie Boyle\,\orcidlink{0000-0001-5927-221X} \affmark{5} \And
  Cléo Lam,\orcidlink{0009-0005-2078-1937} \affmark{5} \And
  Hugo Delhaye,\orcidlink{0009-0002-8540-6394} \affmark{5} \And
  Aude Oliva\,\orcidlink{0000-0002-6920-914X} \affmark{6} \AND
  Lune Bellec\,\orcidlink{0000-0002-9111-0699} \affmark{5,*} \And
  Gemma Roig\,\orcidlink{0000-0002-6439-8076} \affmark{1,*} \And
  Radoslaw M. Cichy\,\orcidlink{0000-0003-4190-6071} \affmark{2,*}
}

\affiliation{1}{Department of Computer Science, Goethe University Frankfurt, Frankfurt am Main, Germany}
\affiliation{2}{Department of Education and Psychology, Freie Universit\"at Berlin, Berlin, Germany}
\affiliation{3}{Centre de recherche de l'institut universitaire de g\'eriatrie de Montr\'eal (CRIUGM), Montr\'eal, Canada}
\affiliation{4}{Boston College, Chestnut Hill, MA, USA}
\affiliation{5}{Universit\'e de Montr\'eal, Montr\'eal, Canada}
\affiliation{6}{Computer Science and Artificial Intelligence Laboratory, Massachusetts Institute of Technology, Cambridge, MA, USA}
\affiliation{*}{These authors jointly supervised this work.}

\correspondence{bersch@em.uni-frankfurt.de}

\begin{document}

\maketitle


\begin{abstract}
Understanding how the brain links perception and action is a central goal of computational neuroscience, yet computational models of the brain are mostly built to predict neural responses to passive perception. To advance brain modeling of joint perception and action, we introduce the 2027 edition of the Algonauts Project challenge, \textit{How the Human Brain Makes Sense of Video Games} (\url{https://algonautsproject.com/2027/}), which brings together artificial and biological intelligence researchers in modeling brain activity during gameplay. In collaboration with the Courtois Project on Neural Modelling (CNeuroMod), we provide gameplay video, audio, controller actions, and game event annotations aligned with over 190 hours of fMRI responses from five subjects to support the development of multimodal brain encoding models that generalize beyond their training distribution. Models are tested on both in-distribution and out-of-distribution games, with the final ranking determined solely by the models' out-of-distribution prediction accuracy. Open to all, the challenge provides transparent, directly comparable results through public leaderboards, and will end with a session at the 2027 Cognitive Computational Neuroscience (CCN) conference in Edinburgh that will feature the winning models. We welcome researchers interested in collaborating with the Algonauts Project by contributing ideas and datasets for future challenges.
\end{abstract}


\begin{figure*}[t!]
    \centering
    \includegraphics[width=\textwidth]{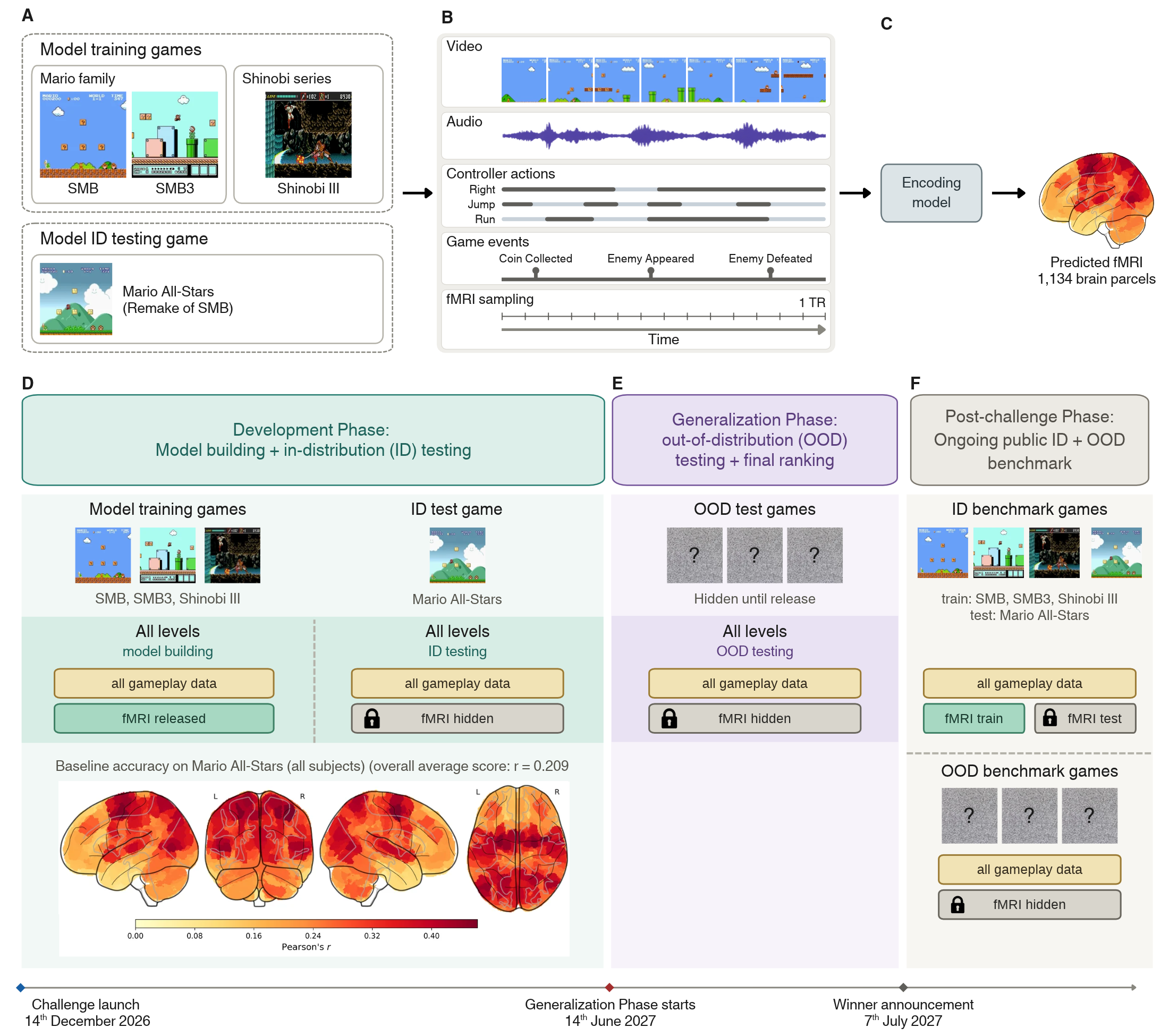}
    \caption{\textbf{Overview of the Algonauts Project 2027 challenge}. \textbf{(A-B)} Challenge participants receive gameplay data in the form of video, audio, controller actions, and game events from four challenge games: \textit{Super Mario Bros.} (SMB), \textit{Super Mario Bros.~3} (SMB3), \textit{Shinobi~III: Return of the Ninja Master} and \textit{Super Mario All-Stars}. \textbf{(C)} This data serves as input to encoding models that predict fMRI responses across 1,134 brain parcels. \textbf{(D)} During the challenge Development Phase, models are trained on released fMRI data from SMB, SMB3, and Shinobi~III, and tested on all recorded levels from \textit{Super Mario All-Stars} for in-distribution (ID) generalization. The brain maps show the prediction accuracy of the challenge baseline model on the ID test data, measured as Pearson's \(r\) for each brain parcel and averaged across the five test subjects. \textbf{(E)} During the Generalization Phase, models are tested on out-of-distribution (OOD) games for OOD generalization, with performance determining the final challenge ranking. All gameplay data are released for both ID and OOD test sets, while the corresponding fMRI responses remain hidden. \textbf{(F)}  During the Post-Challenge Phase, both ID and OOD testing continue as public benchmarks.}
    \label{fig:dataset_overview}
\end{figure*}

\begin{figure*}[t!]
    \centering
    \includegraphics[width=\textwidth]{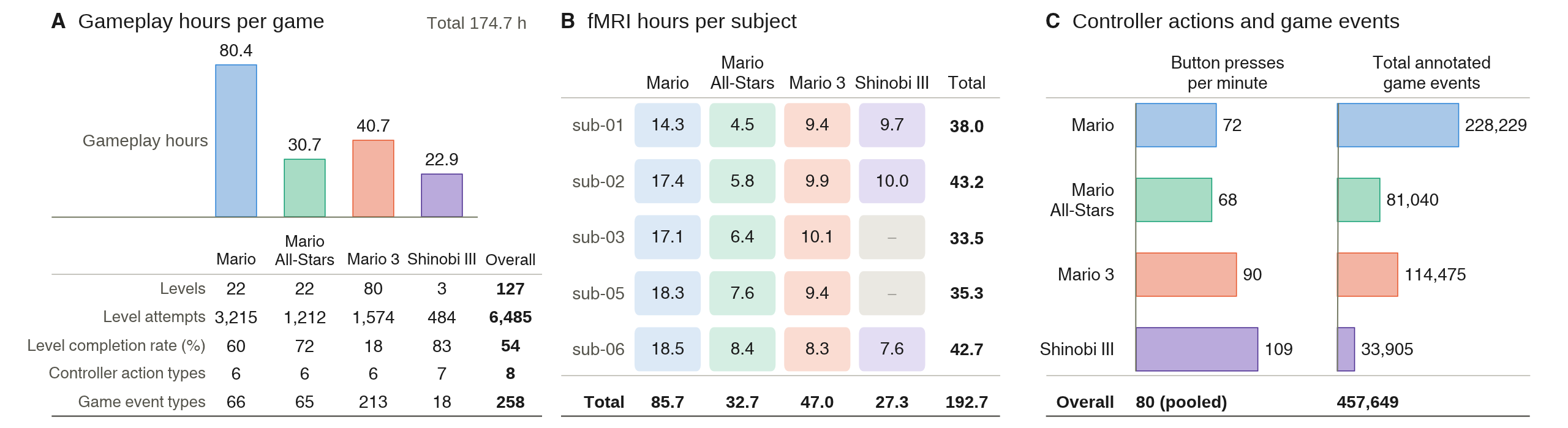}
    \caption{\textbf{Scale and coverage of the gameplay and fMRI data}. \textbf{(A)} Recorded gameplay hours for each game, together with the number of levels, level attempts, level completion rate, controller action types, and game event types. A level attempt starts when a subject begins a level with a full set of lives and can span several lives. The level completion rate is the percentage of attempts completed successfully. Controller action types are distinct buttons or directional inputs, while game event types are distinct annotation labels describing player events, visible objects, and game states. \textbf{(B)} Available fMRI hours for each subject and game, with totals across games shown for each subject. Grey cells indicate that a game was not recorded for a subject. \textbf{(C)} Button presses per minute of recorded gameplay and the total number of annotated game events for each game.}
    \label{fig:dataset_scale}
\end{figure*}

\section{Introduction}

A central goal of computational neuroscience is to predict the brain activity underlying perception, decision-making, and interaction with the environment. Within this broader goal, brain encoding research has focused particularly on perception. This focus also shaped the early challenges of the Algonauts Project, an initiative that brings neuroscience and artificial intelligence researchers together to exchange ideas and pioneer the intelligence frontier. During these challenges, participants built computational models that predicted neural responses to images and videos during passive perception \cite{cichy2019algonauts,cichy2021algonauts,gifford2023algonauts}. The 2025 challenge broadened this perceptual focus to multimodal processing, using movies that combined visual and auditory input with transcripts of spoken language \cite{gifford2024algonauts}. Because cognition involves much more than perception, the Algonauts Project now takes a leap from passive perception to active interaction through video gameplay. In this engaging setting, perception and action form a closed loop: what players see and hear guides their decisions and actions, and those actions shape the sensory input they receive next. In this paper, we introduce the Algonauts Project 2027 challenge, \textit{How the Human Brain Makes Sense of Video Games}, which asks challenge participants to predict brain activity during active gameplay. 

Video games have an established role in both artificial intelligence and cognitive neuroscience. In artificial intelligence, they provide diverse, reproducible environments with measurable goals for developing and comparing reinforcement learning and planning algorithms \cite{bellemare2013arcade}. Researchers also use game benchmarks to measure how efficiently agents learn and how well they apply prior experience to new situations \cite{nichol2018gotta,cobbe2020procgen}. In cognitive neuroscience, researchers use video games to study task state representations, rule learning, prediction errors, and individual brain dynamics \cite{cross2021deep,tomov2023neural,harel2026gamer,Kemtur2023.10.28.564546}. With the Algonauts Project 2027 challenge, we bring these research directions together by asking challenge participants to develop models that predict human brain activity during gameplay and that generalize well both in-distribution (ID) and out-of-distribution (OOD). We release gameplay data in the form of video, audio, controller actions, and game event annotations aligned with fMRI measurements, and encourage participants to integrate these complementary inputs into models that account for neural activity in relation to sensory experience, the subjects' actions, and the events they encounter.


\section{Challenge Information}

\subsection{Framework}

The Algonauts Project 2027 challenge provides a platform for participants to train encoding models that predict human fMRI responses during gameplay, and then to test the generalization of these models both in-distribution (ID) and out-of-distribution (OOD) (Figure~\ref{fig:dataset_overview}).

\subsection{Data}

In collaboration with the Courtois Project on Neural Modelling (\href{https://docs.cneuromod.ca/}{CNeuroMod}), we provide gameplay data and corresponding fMRI responses from five subjects. The three model training games are \textit{Super Mario Bros.}, \textit{Super Mario Bros.~3}, and \textit{Shinobi~III: Return of the Ninja Master} (Figure~\ref{fig:dataset_overview}A). In the Mario games, subjects navigate platform levels by running, jumping, and avoiding or defeating enemies. \textit{Shinobi~III} combines platform navigation with ninja combat, broadening the training data beyond the Mario series with different audiovisual content, controller actions, and game events. For ID testing, we use the version of \textit{Super Mario Bros.} included in \textit{Super Mario All-Stars}, a collection of four Mario remakes. The remake updates the graphics while preserving the original game’s levels and basic actions. For OOD testing, we will provide approximately two hours of gameplay per subject from a separate set of games.

For each game, the gameplay data consist of gameplay video, audio, controller actions, and game event annotations (Figure~\ref{fig:dataset_overview}B). Video and audio document the visual and auditory stimulation presented to the subjects. Controller action annotations describe button presses and holds, while game event annotations identify events such as collecting items, taking damage, defeating enemies, and completing levels. Encoding models use these gameplay data to predict the corresponding fMRI responses (Figure~\ref{fig:dataset_overview}C).

We release the fMRI responses for the model training games and withhold those for the ID and OOD test games. The fMRI responses consist of blood-oxygen-level-dependent (BOLD) time series for the 1,134 parcels of the CNeuroMod 2026 atlas. These time series are produced using the CNeuroMod time series extraction pipeline and contain one response value per parcel every 1.49 seconds. The data are organized by subject, scanning session, and fMRI run. Each fMRI run contains an fMRI time series and corresponding gameplay data that can span multiple level attempts. A level attempt starts when a subject begins a level with a full set of lives and ends when they clear the level or lose their last life, and the same level can be attempted again within or across fMRI runs.

Figure~\ref{fig:dataset_scale} summarizes the model training and ID test data. The OOD game identities and gameplay data remain hidden until the Generalization Phase. Panel A summarizes gameplay per game, pooled across subjects. The four challenge games contain approximately 174 hours of gameplay, with about 144 hours for model training and 30 hours for ID testing. The model training games cover 22 levels in \textit{Super Mario Bros.}, 80 in \textit{Super Mario Bros.~3}, and three in \textit{Shinobi~III}. The ID test data from \textit{Super Mario All-Stars} cover the same 22 levels as the training data from \textit{Super Mario Bros.} The three Mario games contain six controller action types each, while \textit{Shinobi~III} contains seven. Across the four games, the annotations contain 258 distinct game-event labels, excluding controller actions and gameplay video boundary markers.

Figure~\ref{fig:dataset_scale}B shows the fMRI coverage across subjects and games. The fMRI time series comprise 192.7 hours across all subjects and the four challenge games. Their total duration exceeds the gameplay duration because the fMRI runs also include periods outside active gameplay, such as loading screens and fixation periods. For ID and OOD testing, challenge participants will be asked to predict only fMRI responses corresponding to gameplay. Subject coverage differs across games. The three Mario games contain fMRI data from sub-01, sub-02, sub-03, sub-05, and sub-06, while \textit{Shinobi~III} contains fMRI data from sub-01, sub-02, and sub-06. Figure~\ref{fig:dataset_scale}C shows button presses per minute and the total number of annotated game events for each game.

\subsection{Phases}

We host the challenge on Codabench and organize it into two competition phases (Figure~\ref{fig:dataset_overview}D-E). Model predictions are automatically tested on Codabench, first for in-distribution (ID) generalization during the challenge Development Phase, then for out-of-distribution (OOD) generalization during the Generalization Phase to determine the final ranking. After the competition, both tests remain publicly available through the Post-Challenge Phase (Figure~\ref{fig:dataset_overview}F).

\subsubsection{Challenge Development Phase}

The challenge Development Phase runs from \textbf{December 14, 2026, through June 13, 2027}. For model training, we provide gameplay data and corresponding fMRI responses for \textit{Super Mario Bros.}, \textit{Super Mario Bros.~3}, and \textit{Shinobi~III: Return of the Ninja Master}. For ID testing, we release gameplay data for all recorded levels from \textit{Super Mario All-Stars} and keep the corresponding fMRI responses hidden.

Challenge participants submit predicted fMRI responses for \textit{Super Mario All-Stars} to Codabench, where they are automatically scored against the hidden fMRI responses. The public ID leaderboard is automatically updated with the resulting scores after each submission. Challenge participants can use these scores to compare model variants during the challenge Development Phase.

\subsubsection{Challenge Generalization Phase}

The challenge Generalization Phase runs from \textbf{June 14 through June 20, 2027} and tests prediction accuracy on OOD games. We withhold the game identities until this phase begins to limit game-specific preparation.

We provide approximately two hours of gameplay data per subject, with the same gameplay data modalities as during the challenge Development Phase. We keep the corresponding fMRI responses hidden. Challenge participants submit predicted fMRI responses to Codabench for automatic scoring and leaderboard updates. This leaderboard determines the final challenge ranking.

We will announce the winning team and final ranking on \textbf{July 7, 2027}. The three highest-ranked teams will receive monetary prizes and will be invited to present their methods at a dedicated Algonauts session during CCN 2027, which will take place in Edinburgh from \textbf{July 26 through July 29, 2027}. The session will include an overview of the challenge results, presentations by the invited teams, and discussion.

\subsubsection{Post-Challenge Phase}

Following the competitive phases, we will keep both ID and OOD leaderboards as public benchmarks. The corresponding fMRI responses will remain hidden, and challenge participants can submit predicted fMRI responses to Codabench to test future models in both settings and compare their results with submissions from the official challenge.

\subsubsection{Testing and Ranking}

Model predictions are automatically evaluated on Codabench by comparing the predicted fMRI time series with the corresponding withheld measured fMRI responses.

ID testing uses all recorded levels from \textit{Super Mario All-Stars}, comprising approximately 30 hours of gameplay across subjects. OOD testing uses approximately two hours of gameplay per subject. Both test sets contain data from sub-01, sub-02, sub-03, sub-05, and sub-06. 

For each subject and game, the predicted and measured fMRI time series are concatenated across all corresponding gameplay videos in the test set. Pearson's correlation coefficient (\textit{r}) is then calculated between the predicted and measured sequences separately for each of the 1,134 brain parcels. The parcel correlations are averaged to obtain one score per subject and game. For the OOD test set, which contains multiple games, game scores are averaged within each subject, weighting games equally. The scores are then averaged across subjects to obtain a single prediction accuracy score per submission. The ID scores determine submission rankings on the public leaderboard during the challenge Development Phase, whereas the OOD scores determine the final challenge ranking.

\subsection{Rules}

Challenge participants may use any encoding model, pretrained representation, or external training data. However, using any neural responses for the ID or OOD testing data is prohibited.

We allow unlimited submissions per team during the challenge Development Phase and up to ten submissions per team during the Generalization Phase. Each team may participate using only one account. Violations of these restrictions will result in disqualification.

Teams that wish to be considered for the final ranking must publish a report of 4-8 pages describing their encoding model and methodology on a preprint server by \textbf{June 30, 2027}. The top three teams must additionally make their code publicly available by the same deadline.

\subsection{Challenge Baseline Model}

We provide a challenge baseline model as a working example and a first reference point for prediction accuracy. We extracted features from gameplay video, audio, controller actions, and game event annotations and used ridge regression to map the combined features to fMRI responses.

We tested the challenge baseline model on the ID test data from \textit{Super Mario All-Stars}, following the scoring procedure described above. The challenge baseline model achieves an ID prediction accuracy score of \(r = 0.209\). Figure~\ref{fig:dataset_overview}D shows prediction accuracy across brain parcels. We provide a more detailed explanation and the complete implementation in the Development Kit.

\subsection{Development Kit}
To facilitate participation, the challenge provides a Python Development Kit in the form of an interactive notebook. The notebook introduces the dataset, demonstrates how to inspect and align the gameplay data with the fMRI responses, and guides challenge participants through feature extraction and the training of the challenge baseline encoding model. It also shows how to generate predictions in the format required for submission to Codabench. An accompanying tutorial video is available on the challenge website.

\section{Discussion and Outlook}

The Algonauts Project 2027 challenge opens a window onto cognition from sensory input to behavioral output. During gameplay, perception, decision-making, and action form a closed loop in which subjects' actions shape what they see and hear next. We bring these processes into a common brain encoding task, asking how well models predict fMRI responses during active interaction and whether these predictions generalize to OOD games.

\subsection{Modeling Perception and Action During Gameplay}

The 2025 challenge provided multimodal movie stimuli combining video and audio, accompanied by transcripts of spoken language, for predicting brain responses during passive perception. In contrast, active gameplay requires subjects to use sensory information to choose and time actions toward achieving goals within the game. These actions shape subsequent sensory input, requiring subjects to adapt their decisions to the outcomes of their own actions. To model brain responses during this interaction, we provide subjects' controller actions and annotations of the events they trigger or encounter as predictors alongside video and audio.

These recorded actions and events could help models account for a subject's current situation and recent experience when predicting brain responses. During gameplay, subjects interpret the scene and act through an avatar to pursue goals such as collecting items, defeating enemies, or completing a level. A model could, for example, represent a subject's jump in the context of avoiding an enemy or reaching an item. Successes and setbacks may in turn shape subjects' subsequent decisions and actions. Models could use the sequence and frequency of recent events to account for this history, for example when a subject begins a new attempt after several deaths in quick succession. Repeated attempts at the same level can follow different trajectories, producing different sequences of sensory input, actions, and game events. These attempts also allow researchers to investigate whether prior exposure to the level provides additional predictive context while accounting for this variation.

\subsection{Generalization Across Games}

Assessing an encoding model requires considering both its ID prediction accuracy and its ability to generalize to OOD data. Accurate prediction in a familiar setting may rely on relationships specific to that domain, so testing on data from a different distribution helps assess how broadly a model generalizes. As illustrated by the rankings of the 2025 challenge, strong ID performance does not guarantee the same relative performance under OOD conditions, though ID and OOD prediction scores were highly correlated.

Challenge participants who wish to assess cross-game generalization using the released model training data can train on data from \textit{Super Mario Bros.} and \textit{Super Mario Bros.~3} and reserve \textit{Shinobi~III} for validation before the Generalization Phase. This tests model generalization from the two Mario training games to \textit{Shinobi~III}, which adds variation in sensory content, actions, and game events. This validation is only possible for sub-01, sub-02, and sub-06, who have fMRI responses for the two Mario model training games and \textit{Shinobi~III}.

\subsection{Relation to Similar Initiatives}

The Algonauts Project 2027 challenge is related to other initiatives that advance computational modeling of the brain. Brain-Score evaluates models against neural and behavioral measurements \cite{schrimpf2020integrative}, while Sensorium focuses on predicting neuronal responses in mouse visual cortex and includes behavioral information and OOD testing \cite{willeke2022sensoriumcompetitionpredictinglargescale,turishcheva2024dynamic}. \href{https://digitalbrainproject.org/}{The Digital Brain Project} shares the goal of modeling brain activity during active interaction, aiming to develop foundation models of human cognition, reasoning  and decision making by collecting and openly sharing large-scale neural recordings during video gameplay. The Algonauts Project 2027 challenge complements these initiatives by providing a shared prediction task for whole-brain human fMRI responses during active gameplay, with generalization tested across games.

\subsection{Beyond the Competition}

The public benchmark will remain open after the competition, allowing researchers to test future models under the same ID and OOD conditions and compare them with competition submissions from other teams. The released data can also support research beyond the official prediction task, including analyses of brain responses to game events and changes associated with repeated level exposure. Method reports and public code from the leading teams will help researchers examine and extend the approaches developed during the competition.

The Development Kit also serves as a teaching resource and an entry point into brain encoding and NeuroAI. Its interactive notebook provides a working example that links gameplay and fMRI data, thus lowering the barrier for students from neuroscience and computer science to develop and test their own encoding models.

\section*{Acknowledgements}
This work was supported by the BMFTR neuroAI grant GROWUPAI (R.M.C., G.R.), the German Research Foundation (DFG) grant INST 272/297-2 (R.M.C.), DFG project 5368 (Abstract Representations in Neural Architectures, ARENA) and grant RO 6458/5-1 (Learning from the Environment Through the Eyes of Children, LEECHI) (G.R.), and a European Research Council (ERC) Consolidator Grant (ERC-CoG-2024101123101) (R.M.C.). G.R. is also supported by the Hessian Center for Artificial Intelligence (hessian.AI). We thank all  sponsors for supporting the Algonauts Project 2027 Challenge, with special recognition to \href{https://karavela.ai/en}{Karavela }for their generous donation.

\printbibliography

\end{document}